\documentclass[conference]{IEEEtran}
\usepackage[T1]{fontenc}
\usepackage[utf8]{inputenc}
\usepackage{booktabs}
\usepackage{graphicx}
\usepackage{cite}
\usepackage{url}
\usepackage{array}
\newcommand{\nChairHours}{196.6}
\newcommand{\nChairPieces}{69{,}314}
\newcommand{\nChairSuspectPct}{22.1}
\newcommand{\nChairTimePct}{8.3}

\newcommand{\nDayHoursMax}{15.8}
\newcommand{\nDayHoursMedian}{6.7}
\newcommand{\nDayPctMedian}{99.9}
\newcommand{\nDayPctMin}{95.4}
\newcommand{\nDays}{419}
\newcommand{\nDaysBad}{43}
\newcommand{\nDaysParlaMint}{122}
\newcommand{\nDaysProcessed}{462}
\newcommand{\nDaysSite}{297}
\newcommand{\nEndWordPct}{1.2}
\newcommand{\nFirstDay}{2013-08-30}

\newcommand{\nGenderF}{29.1}
\newcommand{\nGenderM}{70.2}

\newcommand{\nGone}{103{,}686}
\newcommand{\nGoneHours}{283.2}

\newcommand{\nHours}{2{,}150.7}
\newcommand{\nLaid}{457{,}307}
\newcommand{\nLastDay}{2022-12-26}
\newcommand{\nLenMax}{29.6}
\newcommand{\nLenMean}{16.9}
\newcommand{\nLenMedian}{17.0}
\newcommand{\nLenOverTwentyfive}{2.7}

\newcommand{\nLenUnderOne}{0.62}
\newcommand{\nLongChecked}{20{,}399}

\newcommand{\nMPno}{12.1}
\newcommand{\nMPyes}{87.1}

\newcommand{\nNoIdHours}{15.9}
\newcommand{\nNoIdPct}{0.7}
\newcommand{\nNotLaid}{558}
\newcommand{\nNoteWords}{18{,}873{,}872}

\newcommand{\nNoteWordsPlacedPct}{99.3}
\newcommand{\nOtherSuspectPct}{3.3}
\newcommand{\nPSDays}{309}
\newcommand{\nPSFirst}{2013-07-09}
\newcommand{\nPSLast}{2022-02-14}
\newcommand{\nParts}{693}
\newcommand{\nPieces}{457{,}865}
\newcommand{\nRateOverall}{128}
\newcommand{\nReadAbbr}{59{,}705}
\newcommand{\nReadAll}{256{,}733}
\newcommand{\nReadAllPct}{1.37}
\newcommand{\nReadDotted}{13{,}499}
\newcommand{\nReadForeign}{527}
\newcommand{\nReadNumbers}{182{,}960}
\newcommand{\nReadSign}{42}

\newcommand{\nSentDayMedian}{7.7}
\newcommand{\nSentDayOverPct}{4.4}
\newcommand{\nSentDayOverTime}{16.4}
\newcommand{\nSentDayPieces}{1{,}662}
\newcommand{\nSentDayWhole}{2{,}554}
\newcommand{\nSentDayWholeTime}{95.9}
\newcommand{\nSentEndPct}{30.2}
\newcommand{\nSentSample}{27{,}729}
\newcommand{\nSentWholePct}{10.9}
\newcommand{\nShortBad}{10{,}477}
\newcommand{\nShortBadPct}{25.9}
\newcommand{\nShortChecked}{40{,}500}
\newcommand{\nSoundNoTextMin}{917}
\newcommand{\nSourceHours}{2{,}609.7}
\newcommand{\nSourceHoursBad}{144.8}
\newcommand{\nSpeakers}{721}
\newcommand{\nSpeakersOverHour}{341}
\newcommand{\nSpeakersOverTen}{50}
\newcommand{\nTextNoSoundWords}{93{,}000}
\newcommand{\nTopFiftyShare}{49.4}
\newcommand{\nTopTenShare}{18.7}
\newcommand{\nTrimEnd}{53{,}827}
\newcommand{\nTrimHours}{6.8}
\newcommand{\nTrimMedian}{0.17}
\newcommand{\nTrimPct}{20.9}
\newcommand{\nTrimPieces}{95{,}868}
\newcommand{\nTrimPninety}{0.44}
\newcommand{\nTrimStart}{50{,}061}
\newcommand{\nWords}{16{,}475{,}560}
\newcommand{\nWordsM}{16.5}
\newcommand{\nWordsPerPiece}{36.0}

\graphicspath{{figures/}}


\begin{document}

\title{Serbian Parliament 2013--2022: \nHours{} Hours of Speech\\ with the Time of Every Word and Every Letter}

\author{\IEEEauthorblockN{Dejan \v{C}ugalj}
\IEEEauthorblockA{cawnai.com}}

\maketitle

\begin{abstract}
We present a set of \nHours{} hours of Serbian parliamentary speech in \nPieces{} pieces, made from \nDays{} sitting days of the
National Assembly of the Republic of Serbia between \nFirstDay{} and \nLastDay. The set holds only days that are not in the
Serbian ParlaSpeech corpus and keeps its columns, so the two can be used together. The text is the official stenographic record,
or the text of ParlaMint for days whose record is not on the site of the Assembly. Text and sound are paired by the date of the
sitting and aligned with the CAWN Etalon Aligner (ECA), which uses no trained model and no GPU; every word and every letter has a
start and an end. A whole day is laid on its sound first, and a day goes on only if at least 95\% of its words outside voting find
a place. We describe what was left out and why: \nGoneHours{} hours, of which the largest part is the speech of the chair,
whose formulaic sentences in the record often differ from what was said. We report the checks that were run on the published set,
the corrections of speaker data, and the limits of the set.
\end{abstract}

\begin{IEEEkeywords}
speech corpus, parliamentary speech, forced alignment, Serbian, speech recognition
\end{IEEEkeywords}

\section{Introduction}
Parliaments publish two things that fit each other unusually well: recordings of long, clear speech and a careful written record
of what was said. The ParlaMint project~\cite{parlamint1,parlamint2} turned the records of many European parliaments into comparable
corpora with rich data about speakers, and the ParlaSpeech collection~\cite{parlaspeechcollection,parlaspeech3} added the sound.
For Serbian, ParlaSpeech-RS~1.0~\cite{parlaspeechrs} offers 896 hours from \nPSDays{} sitting days between \nPSFirst{} and \nPSLast;
its authors report that only about 1{,}000 of almost 4{,}500 audio files had been processed at the time~\cite{parlaspeechcollection}.

This paper describes a set that fills the remaining days of the same period. It was built in a different way: the recording and
the text are paired by the date of the sitting, the text of the whole day is aligned with its sound, and no speech recognition
model takes part in the alignment. Speech recognition is used only as a judge that listens to a part of the result. The set has

\begin{itemize}
\item \nHours{} hours of speech in \nPieces{} pieces of one speaker, from \nDays{} sitting days, with \nWordsM{} million words;
\item the start and the end of every word and every letter of \nLaid{} pieces;
\item the columns of ParlaSpeech-RS, with the same names and order, and further columns on top;
\item a list of every piece that was left out, with the reason.
\end{itemize}

\section{Related Work}
\textbf{ParlaMint} provides the records of parliaments in a common encoding, with speakers, parties, roles and
membership by date~\cite{parlamint1,parlamint2}. We use ParlaMint~5.0~\cite{parlamint5} in two ways: as the source of speaker data,
and as the text of days whose record is not on the site of the Assembly.

\textbf{ParlaSpeech} pairs ParlaMint text with recordings by matching the output of speech recognition against the text, because
the metadata of recordings and records frequently do not match, and then keeps the sentences whose estimated character error
rate is low enough~\cite{parlaspeechcollection}. Version~3.0 adds further layers of annotation~\cite{parlaspeech3}.
A consequence of that design, noted by the authors, is that passages where the record departs from the speech drop out.

\textbf{Forced alignment} is usually done with a trained acoustic model: hidden Markov models in the Montreal Forced
Aligner~\cite{mfa}, or the outputs of a neural network in CTC segmentation~\cite{ctcseg} and WhisperX~\cite{whisperx}.
The aligner used here, ECA~\cite{eca}, has no trained model; it is described in Section~\ref{sec:align} only as far as the set depends on it.

\section{Sources}
\subsection{Days}
The site of the Assembly lists the sittings of each term, with stenographic records, and an archive of video recordings whose
file names carry the date. A day entered the work if it had a recording and a text, was not later than 31~December~2022, and was
\emph{not} among the \nPSDays{} days of ParlaSpeech-RS~1.0. This gave \nDaysProcessed{} sitting days.

\subsection{Text}
The record on the site of the Assembly was preferred, since it is complete and has the opening words of the chair.
The site has no records before June 2016, so for earlier days, and for a few later ones, the text is that of ParlaMint-RS,
written out in the form of a record. On 11 days that have both, the two texts hold the same speeches and share 91--100\% of the words. Of the \nDays{} days of the
set, \nDaysSite{} use the record from the site and \nDaysParlaMint{} the text of ParlaMint (Table~\ref{tab:years}).

A record is not a transcript. It is edited to be read: fillers, repetitions and false starts are not written, and the chair's
short sentences are written after a pattern. The record also contains notes in brackets (applause, interjections), which are
not aligned.

\subsection{Sound}
The video is read as a stream and only the sound is kept, as FLAC, 16~kHz, mono. The good days have \nSourceHours{} hours
of sound; a sitting day has a median of \nDayHoursMedian{} hours and at most \nDayHoursMax.

\begin{table}[!t]
\caption{Sitting days by year: this set and ParlaSpeech-RS 1.0}
\label{tab:years}
\centering
\begin{tabular}{@{}lrrrrr@{}}
\toprule
 & \multicolumn{4}{c}{This set} & PS-RS \\
\cmidrule(lr){2-5}
Year & Days & Site & ParlaMint & Hours & Days \\
\midrule
2013 & 2 & 0 & 2 & 8.7 & 52 \\
2014 & 61 & 0 & 61 & 269.6 & 29 \\
2015 & 35 & 0 & 35 & 149.7 & 30 \\
2016 & 34 & 19 & 15 & 204.0 & 30 \\
2017 & 36 & 36 & 0 & 161.9 & 22 \\
2018 & 58 & 58 & 0 & 330.4 & 29 \\
2019 & 67 & 67 & 0 & 349.0 & 39 \\
2020 & 45 & 41 & 4 & 261.3 & 15 \\
2021 & 46 & 44 & 2 & 263.7 & 59 \\
2022 & 22 & 21 & 1 & 152.4 & 4 \\
\midrule Total & 419 & 297 & 122 & 2{,}150.7 & 309 \\
\bottomrule
\end{tabular}
\end{table}

\begin{figure}[!t]
\centering
\includegraphics[width=\columnwidth]{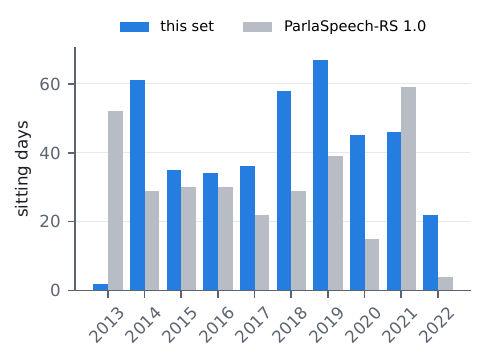}
\caption{Sitting days by year in this set and in ParlaSpeech-RS 1.0. The two sets have no day in common.}
\label{fig:days}
\end{figure}

\section{From a Day to Pieces}
\label{sec:align}
\begin{figure*}[t]
\centering
\includegraphics[width=\textwidth]{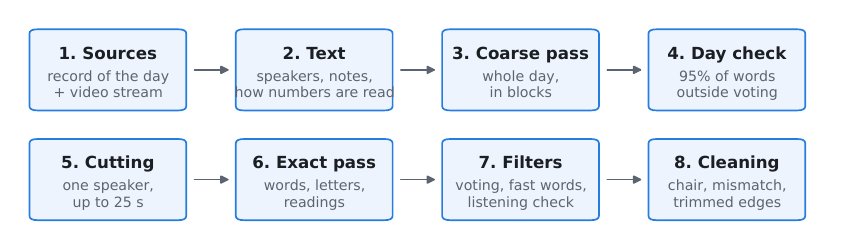}
\caption{The steps of the work for one sitting day, and the cleaning of the whole set at the end.}
\label{fig:pipeline}
\end{figure*}

One sitting day goes through all steps before the next one starts (Fig.~\ref{fig:pipeline}).

\subsection{The aligner}
ECA lays a known text on its sound and returns the start and the end of every word and every letter. According to its
documentation it uses no trained model and no training, and runs on the CPU~\cite{eca}. All alignment in this work ran
on one desktop computer with an eight-core processor.

\subsection{Coarse pass and the check of the day}
The text of the whole day is laid over the sound of the whole day in blocks. The pass can skip text that was never spoken and
sound that was never written down, which answers the two most common faults of the sources: speech that the record does not
hold, and parts of the record without a recording. In the days of the set it placed \nNoteWordsPlacedPct\% of the
\nNoteWords{} words of the text; \nTextNoSoundWords{} words had no sound and \nSoundNoTextMin{} minutes of sound had no text.

\begin{figure}[!t]
\centering
\includegraphics[width=\columnwidth]{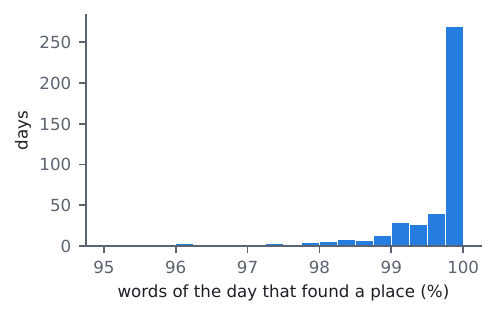}
\caption{Share of the words of a day that found a place in the sound, outside voting, for the \nDays{} days of the set.}
\label{fig:dayshare}
\end{figure}

A day goes on only if at least 95\% of its words outside voting found a place. Of \nDaysProcessed{} days, \nDays{} passed and
\nDaysBad{} (\nSourceHoursBad{} hours of sound) stayed out. In the days that passed, the median share is \nDayPctMedian\%
and the lowest \nDayPctMin\% (Fig.~\ref{fig:dayshare}).

\subsection{Cutting and the exact pass}
A piece is a part of one turn of speech. It is closed at a pause or at the end of a sentence, at the latest at the first word
that passes 25 seconds. Every piece is then laid again on its own.

Numbers, abbreviations and signs are not said as they are written. In the exact pass such a word gets several possible
readings and the sound picks the one that was said; the reading is kept with the word (\texttt{read\_as}), while the text
stays as the record writes it. This concerns \nReadAll{} words (\nReadAllPct\% of the placed words): \nReadNumbers{} numbers,
\nReadAbbr{} abbreviations, \nReadDotted{} words with a dot, \nReadForeign{} foreign words and \nReadSign{} signs.
Numbers are read in their basic form, so the ending of a read number is not always the one that was said.

\subsection{Filters and the listening check}
Three kinds of pieces were left out day by day: the whole run of voting, in which the chair reads nearly identical sentences
hundreds of times; pieces whose first three words came out faster than 0.08 seconds per syllable; and pieces that failed a
listening check. For the check, Whisper large-v3~\cite{whisper} listened to every piece of up to 8 words (\nShortChecked{}
pieces) and to a random sample of about 50 longer pieces per day (\nLongChecked{} pieces). A piece fails if recognition hears less
than half of the words of its text, or a real word before the text begins. Of the short pieces, \nShortBad{}
(\nShortBadPct\%) failed. Recognition is weak on one or two words, so some of these were probably right.

\section{Cleaning the Whole Set}
\subsection{The chair}
When all days were done, the listening sample was read again, now comparing letters: after numbers and abbreviations are
written out, how much of the text differs from what recognition heard. In this sample \nChairSuspectPct\% of the time of the
chair differed by more than 20\% of the letters, against \nOtherSuspectPct\% for all other speakers. The cause is in the source:
the record writes the chair's sentences after a pattern (``Zahvaljujem. Re\v{c} ima \ldots{} Izvolite.''), while the chair says
something else. All speech of the chair was therefore removed: \nChairPieces{} pieces, \nChairHours{} hours, \nChairTimePct\% of
the time of the set before cleaning.

\subsection{Text that does not match the speech}
Of the other speakers, the longer pieces (8 words or more) of the listening sample were removed where more than 20\% of the
letters differ, or at least three words in a row are missing or added. The rule was checked by ear on 20 random pieces above
the threshold: 12 were judged bad, 5 had a small difference and 3 were good. Pieces outside the sample were not listened to
and stay in the set (Section~\ref{sec:limits}).

\subsection{Trimming the edges}
The start and the end of a piece were moved to the quietest point next to the first and the last word, never into a word or a
letter by the measured times. \nTrimPieces{} pieces (\nTrimPct\%) were trimmed, \nTrimStart{} at the start and \nTrimEnd{} at the
end, by a median of \nTrimMedian{} seconds; 90\% of the cuts are at most \nTrimPninety{} seconds. In all, \nTrimHours{} hours of
silence, noise and words of the neighbouring piece were cut away.

\subsection{What is left out}
Table~\ref{tab:gone} lists everything that is not in the set: \nGone{} pieces, \nGoneHours{} hours. Every piece is listed in a
report in the repository with its id, date, speaker, reason, time in the recording of the day and length.

\begin{table}[!t]
\caption{Pieces left out of the set}
\label{tab:gone}
\centering
\begin{tabular}{@{}>{\raggedright\arraybackslash}p{3.9cm}rrr@{}}
\toprule
Reason & Pieces & Hours & Mean (s) \\
\midrule
Chair & 69{,}314 & 196.6 & 10.2 \\
Voting run & 17{,}935 & 61.6 & 12.4 \\
Squeezed words & 3{,}815 & 10.1 & 9.6 \\
Text does not match the speech (listening check) & 1{,}731 & 7.1 & 14.8 \\
Shifted sound (listening check) & 10{,}302 & 6.0 & 2.1 \\
Word before the text (listening check) & 588 & 1.8 & 11.1 \\
Sound much longer than the text (final review) & 1 & 0.0 & 71.3 \\
\midrule Total & 103{,}686 & 283.2 & 9.8 \\
\bottomrule
\end{tabular}
\end{table}

\section{Speaker Data}
The columns about the speaker follow ParlaSpeech-RS. Up to 31~July~2022 they come from ParlaMint-RS~5.0: the label of the
record is matched to a person by the set of words of the name, and if several persons fit, to the one who is a member or a
minister on that day; if several still fit, nothing is guessed. From 1~August~2022 (the 13th term, which ParlaMint~5.0 does not
cover) they come from the list of members on the site of the Assembly. Whether a party is in the coalition or in the opposition
follows the government of the day.

The final review of the set found pieces without a speaker and wrong values of gender. Three kinds of corrections were applied,
only where the evidence leaves no doubt (Table~\ref{tab:fixes}). A label without a person was tied to one when it differs by one
letter from exactly one person active on that day (``SVETALNA'' for Svetlana), or carries one more surname. Gender was changed
from male to female where the records use the female form with the name (``narodna poslanica'', ``gospo\dj{}a''), or the first name
is only female; the male form is no evidence, since the records write ``narodni poslanik'' for women too. Each correction is noted
in the piece itself, and the label is left as the record writes it.

\begin{table}[!t]
\caption{Corrections of speaker data}
\label{tab:fixes}
\centering
\begin{tabular}{@{}>{\raggedright\arraybackslash}p{3.6cm}rrr@{}}
\toprule
Correction & Pieces & Hours & Speakers \\
\midrule
Speaker found for a mistyped or longer label & 2{,}971 & 14.1 & 72 \\
Gender corrected (M to F) & 1{,}577 & 7.5 & 10 \\
Gender filled in by the first name & 1{,}097 & 4.8 & 22 \\
\bottomrule
\end{tabular}
\end{table}

\section{The Set in Numbers}
The set has \nPieces{} pieces and \nHours{} hours of speech in \nParts{} files. \nLaid{} pieces have the times of words and
letters; \nNotLaid{} have none and say why. There are \nWords{} words with times, \nWordsPerPiece{} per piece on average, at
\nRateOverall{} words per minute.

\begin{figure}[!t]
\centering
\includegraphics[width=\columnwidth]{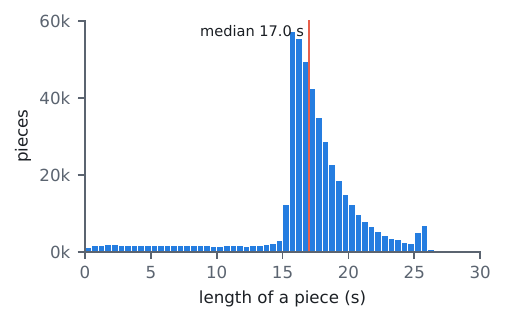}
\caption{Length of the pieces.}
\label{fig:len}
\end{figure}

\textbf{Length.} The median piece is \nLenMedian{} seconds long and the mean \nLenMean{} (Fig.~\ref{fig:len}). \nLenOverTwentyfive\%
are longer than 25 seconds, where the last word passed the limit; the longest is \nLenMax{} seconds. \nLenUnderOne\% are shorter
than one second.

\begin{figure}[!t]
\centering
\includegraphics[width=\columnwidth]{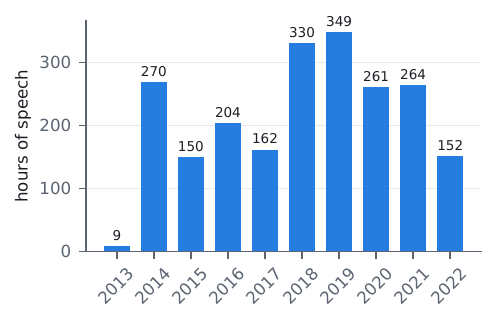}
\caption{Hours of speech by year.}
\label{fig:hours}
\end{figure}

\textbf{Time.} Table~\ref{tab:years} and Fig.~\ref{fig:hours} give the hours by year, Table~\ref{tab:terms} by term of the Assembly.

\begin{table}[!t]
\caption{Hours of speech by term of the Assembly}
\label{tab:terms}
\centering
\begin{tabular}{@{}llrr@{}}
\toprule
Term & From & Hours & \% \\
\midrule
9th & 2012-05-31 & 8.7 & 0.4 \\
10th & 2014-04-16 & 507.0 & 23.6 \\
11th & 2016-06-03 & 1{,}087.2 & 50.5 \\
12th & 2020-08-03 & 407.4 & 18.9 \\
13th & 2022-08-01 & 140.4 & 6.5 \\
\bottomrule
\end{tabular}
\end{table}

\begin{figure}[!t]
\centering
\includegraphics[width=\columnwidth]{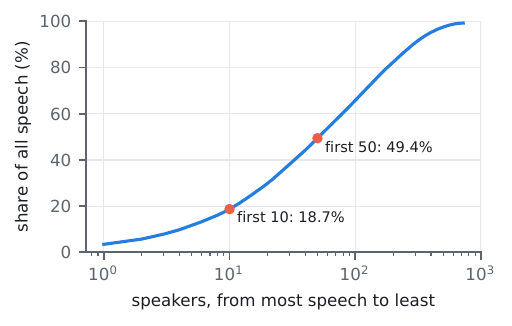}
\caption{Share of all speech held by the speakers with most speech.}
\label{fig:conc}
\end{figure}

\begin{figure}[!t]
\centering
\includegraphics[width=\columnwidth]{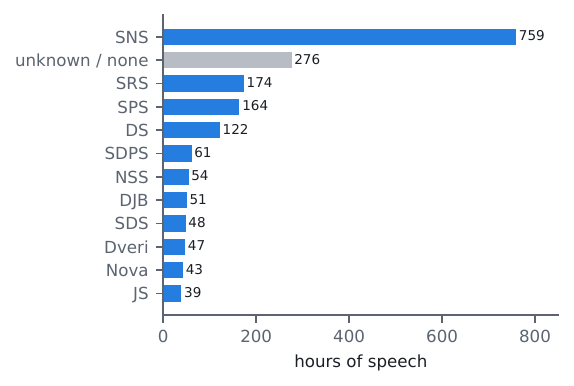}
\caption{Hours of speech of the twelve largest groups by party. Grey: speakers without a party in the source, mostly ministers and guests.}
\label{fig:parties}
\end{figure}

\textbf{Speakers.} \nSpeakers{} speakers have a known id; \nSpeakersOverHour{} of them have an hour of speech or more and
\nSpeakersOverTen{} ten hours or more. The ten speakers with most speech hold \nTopTenShare\% of it and the first fifty
\nTopFiftyShare\% (Fig.~\ref{fig:conc}, Table~\ref{tab:speakers}). \nNoIdHours{} hours (\nNoIdPct\%) have no speaker id.
Women hold \nGenderF\% of the speech and men \nGenderM\%; members of parliament hold \nMPyes\% and others, mostly ministers
and guests, \nMPno\% (Table~\ref{tab:cat}). Table~\ref{tab:parties} and Fig.~\ref{fig:parties} give the hours by party.

\begin{table}[!t]
\caption{The twelve speakers with most speech}
\label{tab:speakers}
\centering
\begin{tabular}{@{}lllrr@{}}
\toprule
Speaker & Party & G. & Hours & Pieces \\
\midrule
Rističević, Marijan & SNS & M & 74.5 & 16{,}532 \\
Martinović, Aleksandar & SNS & M & 48.9 & 10{,}785 \\
Radeta, Vjerica & SRS & F & 46.3 & 9{,}547 \\
Orlić, Vladimir & SNS & M & 41.1 & 8{,}377 \\
Atlagić, Marko & SNS & M & 40.2 & 8{,}449 \\
Arsić, Veroljub & SNS & M & 33.9 & 8{,}084 \\
Tomić, Aleksandra & SNS & F & 31.6 & 6{,}181 \\
Jovanović, Neđo & SPS & M & 29.2 & 6{,}213 \\
Đurišić, Marko & SDS & M & 28.4 & 6{,}453 \\
Čomić, Gordana & - & F & 28.2 & 6{,}068 \\
Milićević, Đorđe & SPS & M & 28.1 & 5{,}916 \\
Vučić, Aleksandar & - & M & 27.9 & 6{,}335 \\
\bottomrule
\end{tabular}
\end{table}

\begin{table}[!t]
\caption{Hours of speech by gender and by membership}
\label{tab:cat}
\centering
\begin{tabular}{@{}lrr@{}}
\toprule
 & Hours & \% \\
\midrule
\multicolumn{3}{@{}l}{\textit{Gender}} \\
\quad M & 1{,}508.8 & 70.2 \\
\quad F & 625.9 & 29.1 \\
\quad unknown (\texttt{-}) & 16.0 & 0.7 \\
\multicolumn{3}{@{}l}{\textit{Member of parliament}} \\
\quad MP & 1{,}872.7 & 87.1 \\
\quad notMP & 261.1 & 12.1 \\
\quad unknown (\texttt{-}) & 16.9 & 0.8 \\
\bottomrule
\end{tabular}
\end{table}

\begin{table}[!t]
\caption{Hours of speech by party}
\label{tab:parties}
\centering
\begin{tabular}{@{}lrrr@{}}
\toprule
Party & Pieces & Hours & \% \\
\midrule
SNS & 160{,}775 & 759.4 & 35.3 \\
unknown / none (\texttt{-}) & 58{,}861 & 276.1 & 12.8 \\
SRS & 37{,}460 & 173.5 & 8.1 \\
SPS & 34{,}464 & 164.1 & 7.6 \\
DS & 26{,}765 & 121.8 & 5.7 \\
SDPS & 12{,}487 & 60.8 & 2.8 \\
NSS & 12{,}178 & 54.5 & 2.5 \\
DJB & 10{,}583 & 50.7 & 2.4 \\
SDS & 10{,}653 & 48.2 & 2.2 \\
Dveri & 10{,}113 & 47.3 & 2.2 \\
Nova & 9{,}101 & 42.7 & 2.0 \\
JS & 8{,}037 & 39.1 & 1.8 \\
other (41) & 66{,}388 & 312.7 & 14.5 \\
\bottomrule
\end{tabular}
\end{table}

\section{Checks of the Published Set}
After the cleaning, the whole set was read back from the repository and compared with the records of the work
(Table~\ref{tab:checks}). After the corrections of speaker data, the speaker columns of all \nParts{} files were read back once
more and compared, piece by piece, with their state before; the checksum of every file in the repository equals that of the
file that passed the check before it was sent.

\begin{table}[!t]
\caption{Checks of the published set}
\label{tab:checks}
\centering
\begin{tabular}{@{}>{\raggedright\arraybackslash}p{5.9cm}r@{}}
\toprule
Check & Found \\
\midrule
Days where pieces and seconds equal the record of the cleaning & 419 of 419 \\
Pieces of the chair & 0 \\
Pieces of the listening check that should be out & 0 \\
Ids that occur twice & 0 \\
Empty text & 0 \\
Date in \texttt{id} different from \texttt{date} & 0 \\
Words whose place lies outside the text & 0 \\
Words whose time lies outside the sound & 0 \\
Pieces changed outside the list of speaker corrections & 0 \\
\bottomrule
\end{tabular}
\end{table}

\section{Limits}
\label{sec:limits}
\textbf{The record is not a transcript.} Fillers, repetitions and false starts are not written down, so the times around them
cannot be exact.

\textbf{Not every piece was listened to.} Only short pieces and a daily sample of longer ones were checked by speech
recognition. From the sample, about \nOtherSuspectPct\% of the time of the speakers other than the chair is estimated to differ
from the text by more than 20\% of the letters; such pieces outside the sample are in the set. This is an estimate, not a count.

\textbf{Pieces are not sentences.} Pieces are closed at pauses, so most of them start or end inside a sentence: in a sample of
\nSentSample{} pieces, \nSentEndPct\% end at the end of a sentence and \nSentWholePct\% are whole sentences. Since every word has
its time, sentences can be built from the pieces without a new alignment, and a script that does so is published with the set.
On one day (\nSentDayPieces{} pieces) it gives \nSentDayWhole{} whole sentences with \nSentDayWholeTime\% of the time of the day,
a median of \nSentDayMedian{} seconds; \nSentDayOverPct\% of them are longer than 30 seconds and hold \nSentDayOverTime\% of the time.

\textbf{No reference times.} There is no manual alignment of this material. The precision of the word and letter times is
known only through the checks described here; it was not measured against a reference.

\textbf{No chair and no voting.} A model trained on the set will not hear the chair's formulas or the voting.

\textbf{Speaker data.} \nNoIdHours{} hours have no speaker id: the speaker is a guest who is not in ParlaMint-RS, or the label
could not be tied to one person with certainty. For some members of the 13th term the party is missing. Gender filled in by the
first name was not checked against another source.

\textbf{Cut sentences.} \nEndWordPct\% of the pieces end with a single capitalised word after the end of a sentence; some of
these are the first word of the next sentence. How many was not measured.

\textbf{Numbers} are read in their basic form; a word read by rule has approximate times and no letter times.

\section{Availability}
The set is published on Hugging Face: \url{https://huggingface.co/datasets/datatab/serbian-parliament-2013-2022-aligned}.
The text for days without a record on the site of the Assembly and the speaker data come from ParlaMint~5.0, which is under
CC~BY~4.0. The set is under CC~BY-SA~4.0, the licence of ParlaSpeech-RS~1.0, whose columns it follows. The sound and the records
are official materials of the National Assembly. The aligner is free software~\cite{eca}.

\section{Conclusion}
Pairing a record with its recording by date and aligning the whole day made it possible to use sitting days of the Serbian
parliament that were not in ParlaSpeech-RS: \nDays{} days and \nHours{} hours, with the time of every word and letter. The
largest single loss, the speech of the chair, comes from the way the record is written and not from the alignment. What the set
lacks most is a measurement of its times against a manual reference.

\bibliographystyle{IEEEtran}
\bibliography{refs}

\end{document}